\documentclass{optica-article}
\usepackage{float}
\usepackage{booktabs}
\usepackage{amsmath}
\usepackage{graphicx}
\usepackage{multirow}
\newcommand{\datasetname}[1]{%
	\multirow{6}{*}{\rotatebox[origin=c]{90}{\footnotesize #1}}%
}
\journal{opticajournal} 

\articletype{Research Article}

\usepackage{lineno}

\begin{document}
\title{Thermal Infrared and Visible Image Registration via Structural Evidence-Guided Residual Field Reconstruction}

\author{
	Ligen Shi,\authormark{1,2}
	Chang Liu,
	Yufei Chen,
	Shuchen Sun,
	Jirui Chen,
	and Jun Qiu{*}
}

\address{
	\authormark{1}College of Computer Science
	(College of Software), Inner Mongolia University,
	Hohhot 010021, China
}

\email{\authormark{2}ligenshi0826@gmail.com}

\begin{abstract*}
	Differences in imaging mechanisms and spatial sampling complicate correspondence estimation between thermal infrared and visible images. Moreover, viewpoint differences and scene depth variations can introduce spatially varying misalignment. A registration method based on structural evidence-guided residual field reconstruction (SE-RFR) is proposed. The geometric mapping is represented as the sum of a global similarity transformation and a continuous
	residual field. Phase structure and contour geometry are fused through adaptive compatibility estimation and bidirectional reliability assessment. Thin-plate splines guide local correspondence refinement at native resolution, while Gaussian radial basis functions reconstruct the residual field. The compensation magnitude is adaptively determined by observation noise and geometric constraints. Experiments were conducted on four datasets, including two public datasets and two self-collected datasets acquired using different dual-spectrum imaging systems. SE-RFR achieved an overall registration success rate of 97.65\% at a threshold of 20 visible-image pixels. On three of the four datasets, the normalized median error was reduced by 21.5\%--58.5\% relative to the best baseline on each dataset.
\end{abstract*}

\section{Introduction}
\label{sec:introduction}

Registration of thermal infrared (TIR) and visible (VIS) images establishes geometric correspondences between imaging modalities. It is fundamental to multimodal remote sensing image analysis, information fusion, and optoelectronic measurement~\cite{li2025deep,geng2025feature}. VIS images primarily capture surface reflectance and provide detailed texture, color, and contour information. TIR images primarily depict the distribution of thermal radiation, which depends on factors such as object temperature and surface emissivity. The two modalities provide complementary information about a scene. However, their different imaging mechanisms can produce different intensity distributions, local contrasts, and boundary responses for the same physical structure. These differences complicate the estimation of cross-modal geometric correspondences.

\begin{figure*}[!t]
	\centering
	\includegraphics[width=\textwidth]{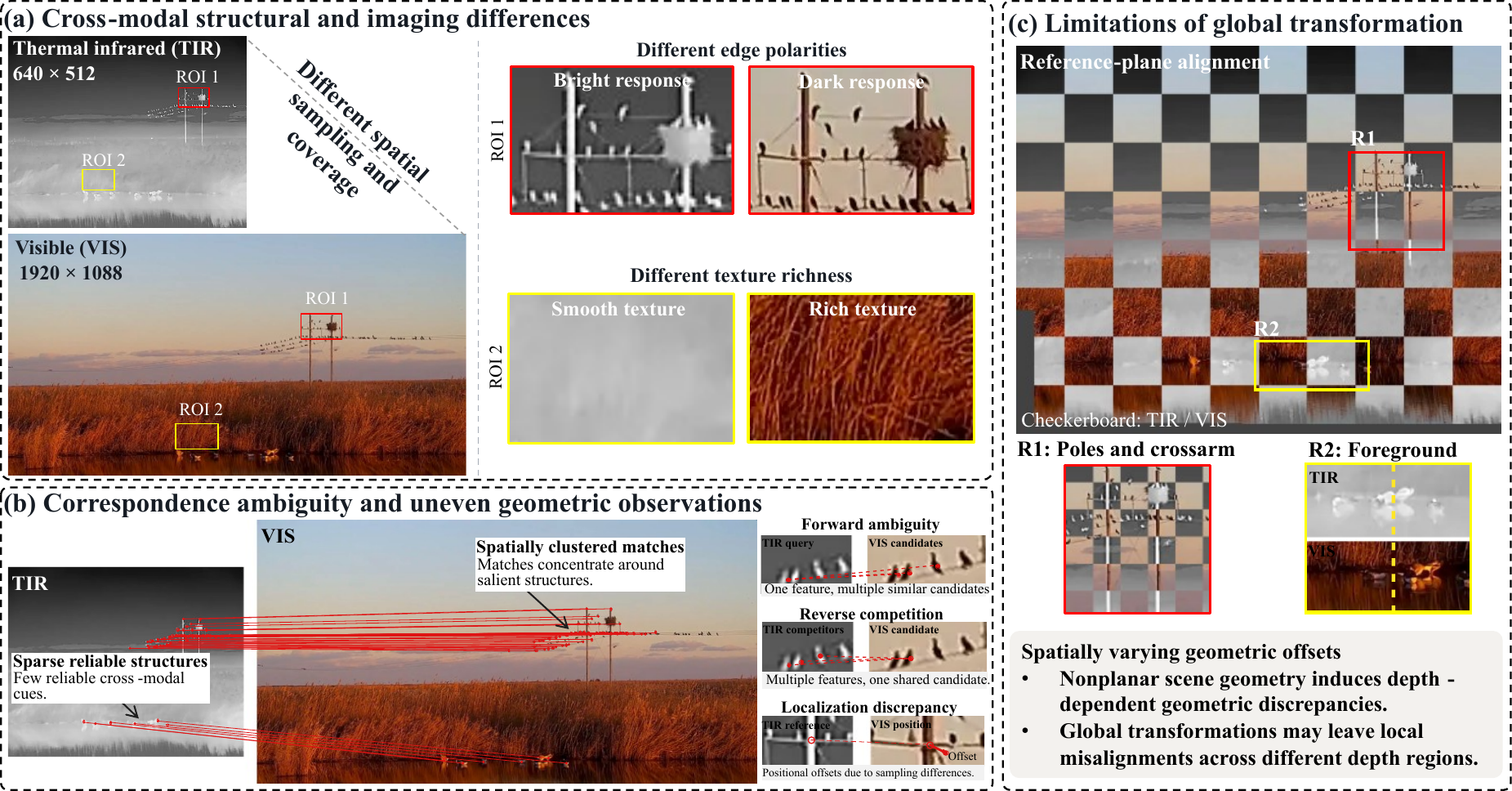}
	\caption{Challenges in thermal infrared and visible image registration. (a) Cross-modal discrepancies in spatial sampling, edge polarity, and texture details. (b) Matching ambiguity, uneven spatial distribution, and localization errors of correspondences. The correspondences are manually annotated, and the candidate associations are illustrated schematically. (c) Simulated local geometric discrepancies after reference-plane alignment, illustrating the limitations of a single global transformation.}
	\label{fig:motivation}
\end{figure*}

In practical dual-spectrum imaging systems, TIR and VIS sensors often differ in spatial resolution, field of view (FOV), and viewpoint because of detector fabrication constraints, hardware costs, and optical configurations~\cite{vasile2025uav,sun2026multiresolution}. Differences in spatial sampling and FOV affect the pixel scale and level of detail at which the same physical structure is represented. Differences in radiometric response can also cause edge polarity reversals and loss of local texture, as shown in Fig.~\ref{fig:motivation}(a). Under these conditions, structures identifiable in both modalities are often concentrated in a few salient regions. Repetitive structures and locally similar contours can introduce matching ambiguities. Differences in boundary responses further reduce localization accuracy, as shown in Fig.~\ref{fig:motivation}(b). When the sensors are displaced relative to each other and scene depth varies substantially, parallax can differ across depth layers. Spatially varying misalignment may persist in other
regions even after structures on a reference plane have been aligned, as shown in Fig.~\ref{fig:motivation}(c). Two related problems therefore arise when TIR and VIS images differ in resolution and FOV. Reliable correspondences must be established despite differences in structural responses, and a spatially varying geometric mapping must be recovered from limited geometric observations.

To reduce the effects of cross-modal radiometric differences on registration, image similarity measures have been developed based on statistical dependence, local structural descriptors, and representation learning. In mutual information methods~\cite{maes1997multimodality}, dependence between modalities is measured from the joint distribution of image intensities. The normalized total gradient (NTG)~\cite{chen2018normalized} defines a multispectral registration objective based on gradient differences. Structure consistency enhancement~\cite{cao2020boosting} improves registration accuracy by making structures more comparable across modalities. In these approaches, geometric transformations can be estimated directly from image regions. However, substantial scale differences, limited FOV overlap, or large initial misalignment can cause
the regions used to compute similarity to contain substantially different image content. This complicates the optimization of transformation parameters.

In local feature methods, correspondences are established by detecting and describing local structures that are repeatable across modalities. The scale-invariant feature transform (SIFT)~\cite{lowe2004distinctive} describes image structure through the spatial and orientation distributions of local gradients. Both gradient magnitude and orientation are sensitive to cross-modal radiometric differences. For optical and synthetic aperture radar (SAR) images, optical-to-SAR SIFT (OS-SIFT)~\cite{xiang2018sift} modifies gradient computation and orientation description to mitigate radiometric differences and improve robustness to appearance changes. The radiation-variation insensitive feature transform (RIFT)~\cite{li2020rift} and its extension, RIFT2~\cite{li2023rift2}, use phase congruency and log-Gabor filter responses to extract structural features that are relatively stable under radiometric changes. The matching method for multimodal remote sensing images (3MRS)~\cite{fan2022three} combines phase structure descriptors with three-dimensional phase correlation in a coarse-to-fine matching strategy to improve correspondence localization. The weighted structure saliency feature (WSSF)~\cite{wssf2024} combines edge confidence, phase features, and directional filter responses. To address scale variations across modalities, the scale- and rotation-invariant feature transform (SRIF)~\cite{li2023multimodal} and the position-orientation-scale guided geometric and intensity-invariant feature transformation (POS-GIFT)~\cite{hou2024pos} improve local feature matching through scale adaptation and geometric invariance, respectively. The hierarchical intrinsic major orientation (HIMO) method~\cite{gao2026himo} combines intrinsic major orientations, a polar pyramid descriptor, and cascaded multiscale matching to improve robustness to changes in modality and geometry. For TIR--VIS registration, Chen et al.~\cite{chen2024highly} combined edge detection and phase congruency to extract structures shared by both modalities and reduce the effects of local appearance differences.

Recent deep learning methods have improved correspondence estimation through feature representation learning and information exchange between images. SuperGlue~\cite{sarlin2020superglue} models associations between local features using a graph neural network and attention. Local feature matching with transformers (LoFTR)~\cite{sun2021loftr} establishes correspondences without a feature detector. Robust dense feature matching (RoMa)~\cite{edstedt2024roma} further addresses dense matching under complex appearance changes. To account for appearance differences across modalities, contrastive multimodal image representation (CoMIR)~\cite{pielawski2020comir} uses contrastive learning to obtain consistent image representations. The cross-modal feature matching transformer (XoFTR)~\cite{tuzcuoglu2024xoftr} was designed for TIR--VIS matching. Modality invariant image matching (MINIMA)~\cite{ren2025minima} improves adaptation to different modality combinations through multimodal dataset construction and feature learning. Geometric alignment across modalities has also been improved through joint image registration and fusion~\cite{xu2023murf,tang2025c2rf}. Although cross-modal associations can be learned from training data, applicability across sensor configurations and imaging conditions still depends on the coverage of the training data.

Despite these advances in structural comparability across modalities, local structural similarity alone provides an incomplete measure of correspondence reliability. Phase structure describes local phase relationships among frequency components. Contour geometry characterizes the spatial distribution and orientation of boundaries. Because of differences in spatial sampling, boundary smoothing, and local texture, the discriminative power of each type of evidence varies across regions. The distributions of descriptor distances may also differ. A fixed scale for mapping distances to similarities can therefore give the two types of evidence disproportionate influence on candidate evaluation. In scenes with repetitive buildings or parallel boundaries, a TIR keypoint may have several VIS candidates with
similar structural responses. Conversely, several TIR keypoints may compete for the same VIS candidate. The former case concerns forward discrimination among candidates, and the latter concerns reverse competition. To exploit the complementarity of the two types of evidence while mitigating differences in distance scale and local structural ambiguity, both descriptor distance statistics and bidirectional candidate associations must be considered.

Reliable correspondences provide the observations needed to estimate a geometric mapping. Global models such as similarity transformations, affine transformations, and homographies describe the overall geometry between images with few parameters. When viewpoint differences and scene depth variations produce spatially varying parallax, a single global model may fail to align all regions simultaneously. Spatially varying projective transformations~\cite{zaragoza2014apap} and moving least squares deformation~\cite{schaefer2006mls} increase model flexibility through location-dependent local transformations. The thin-plate spline (TPS) model~\cite{bookstein1989principal}, B-spline free-form deformation models~\cite{rueckert1999nonrigid}, and radial basis function (RBF) models~\cite{fornefett2001radial} provide a mathematical basis for reconstructing continuous deformation fields from discrete geometric observations. Robust point matching~\cite{chui2003new}, coherent point drift~\cite{myronenko2010point}, and vector field consensus~\cite{ma2014robust} reduce the influence of outliers on geometric estimation through correspondence estimation, probabilistic modeling, and motion field consistency, respectively.

For TIR and VIS images, the reconstruction of a continuous geometric mapping is constrained by the spatial distribution and localization accuracy of the observations. Initial correspondences tend to cluster around salient structures shared by both modalities, leaving other regions with insufficient geometric observations. Propagating geometric information from existing correspondences can guide the search for additional correspondences in sparsely sampled regions. Gaussian RBFs provide a smooth representation of spatially varying displacements. Their responses decay with distance from the control points, allowing local geometric variations to be modeled through the kernel bandwidth.
However, a narrow bandwidth limits the propagation of geometric information in sparsely sampled regions, whereas a broad bandwidth may oversmooth local displacement variations. This trade-off makes it difficult to accommodate both coarse geometric prediction and fine residual reconstruction with a single spatial scale. The former requires geometric information to be propagated over relatively large distances, whereas the latter relies on local observations to recover spatially varying geometric discrepancies. Furthermore, inaccurate or insufficient geometric observations may lead to excessive local compensation, even when the reconstructed displacement field is smooth. The analytical derivatives of Gaussian RBFs allow local area changes to be evaluated through the Jacobian determinant of the geometric mapping~\cite{fornefett2001radial,liu2024jacobian}. These considerations motivate the separation of coarse geometric prediction from fine residual reconstruction and the regulation of residual compensation according to observation quality and geometric constraints.

A TIR--VIS registration method based on structural evidence-guided residual field reconstruction (SE-RFR) is proposed. The cross-modal mapping is represented as the sum of a global similarity transformation and a continuous residual field. Reliable cross-scale correspondences are established by exploiting the complementarity of phase structure and contour geometry. A dual-kernel model is used to augment sparse geometric observations and reconstruct a fine residual field. The compensation magnitude is then adapted to the signal-to-noise ratio (SNR) of the residual observations and the local area changes induced by the geometric mapping. The main contributions are as follows.
\begin{itemize}
\item A reliability-guided method is proposed for matching structural evidence across modalities. Phase structure and contour geometry descriptors are constructed over scale-adaptive local support regions. Structural compatibility is adapted to the distance statistics of each type of evidence. Reliability is assessed from forward discrimination and reverse competition in the joint candidate set. This reduces the effects of spatial sampling differences, differences in descriptor distance scales, and local structural ambiguities on matching.

\item A dual-kernel residual field model is developed to augment geometric observations and refine registration. Sparse geometric residuals are propagated with a TPS kernel to guide local correspondence search and refinement for additional structural points at native resolution. A continuous residual field is then reconstructed using Gaussian RBFs, neighborhood residual consistency, and robust estimation. The two kernels thus couple coarse geometric prediction with fine local compensation.

\item A residual field shrinkage method is proposed that accounts for both observation quality and geometric constraints. Noise energy is estimated from residual differences between neighboring observations. The fraction of residual energy attributable to the signal sets an upper bound on the shrinkage coefficient. The analytical quadratic dependence of the relative Jacobian determinant on this coefficient is used to determine the final compensation magnitude subject to displacement and local area constraints, thereby limiting excessive local deformation.
\end{itemize}

\section{Method}

Given a TIR image $I_T$ and a VIS image $I_V$, the objective is to establish a continuous geometric mapping from the TIR image domain $\Omega_T$ to the VIS image domain $\Omega_V$. To account for both global geometric differences and spatially varying local misalignment between modalities, the mapping is expressed as the sum of a global similarity transformation and a continuous residual field,
\begin{equation}
	\mathcal{T}(\mathbf{p}) = \mathbf{A}\mathbf{p}+\mathbf{t} +\eta\mathbf{d}(\mathbf{p}),
	\label{eq:overall_mapping}
\end{equation}
where $\mathbf{p}\in\Omega_T$ denotes a point in the original TIR image coordinate system. The linear component and translation vector of the global similarity transformation are denoted by $\mathbf{A}=s\mathbf{R}$ and $\mathbf{t}$, respectively. The continuous residual field is denoted by $\mathbf{d}(\mathbf{p})$, and $\eta\in[0,1]$ is its shrinkage coefficient.

\begin{figure*}[!tb]
	\centering
	\includegraphics[width=\textwidth]{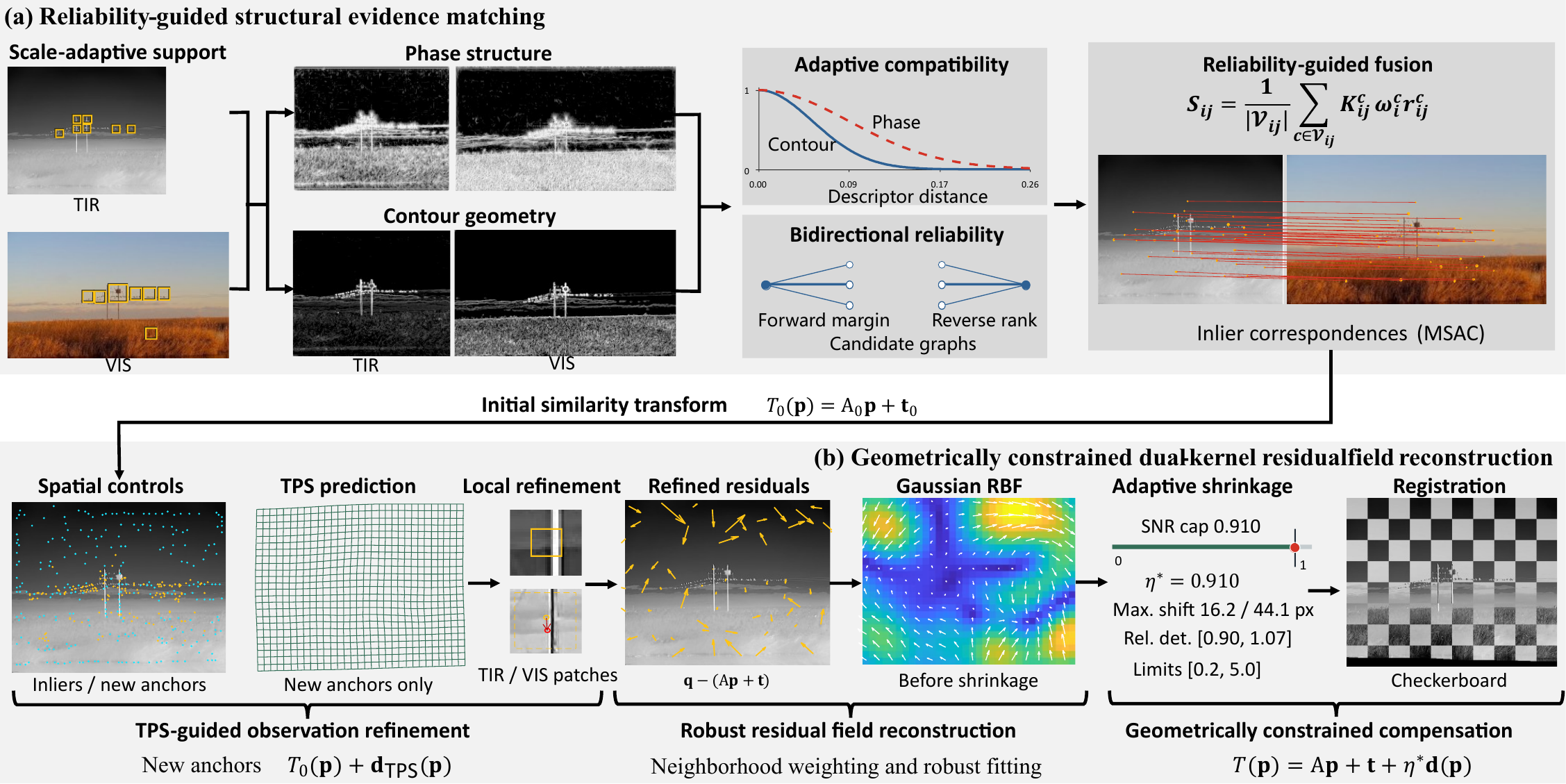}
	\caption{Overview of the proposed SE-RFR method.}
	\label{fig:framework}
\end{figure*}

The SE-RFR framework for estimating the mapping in~\eqref{eq:overall_mapping} is shown in Fig.~\ref{fig:framework}. It consists of reliability-guided structural evidence matching and geometrically constrained dual-kernel residual field reconstruction. In the first component, complementary evidence from phase structure and contour geometry is combined using forward discrimination and reverse competition among candidates to establish reliable cross-modal correspondences. In the second component, the long-range spatial influence of the TPS kernel guides the refinement of geometric observations. The continuous residual field is reconstructed by exploiting the spatial decay of the Gaussian kernel and accounting for observation reliability. Residual energy analysis and analytical Jacobian constraints regulate local geometric compensation. A continuous geometric mapping is thus recovered from discrete structural correspondences.

\subsection{Reliability-Guided Structural Evidence Matching}
\label{sec:structural_matching}

Differences in imaging mechanisms and spatial sampling can cause the same physical structure to exhibit different response scales, edge polarities, and local saliency in TIR and VIS images. Scale-adaptive descriptors are constructed from complementary phase structure and contour geometry information. Evidence fusion is guided by the reliability of the candidates, as assessed through forward discrimination and reverse competition.

To mitigate the effects of differences in spatial sampling and local structural responses, multiscale structures are detected at a common working resolution. The local feature scale is estimated independently for each keypoint from difference-of-Gaussians (DoG) responses to determine the spatial support of its descriptors. Phase structure is represented by directional phase congruency responses derived from log-Gabor filtering. Contour geometry is represented by the distribution of unsigned gradient orientations. Spatial pooling over a fixed grid within each scale-adaptive support region, followed by normalization, yields two
descriptors of equal dimensionality.

For a TIR keypoint $\mathbf{p}_i$ and a VIS keypoint $\mathbf{q}_j$, let $\mathbf{f}_{T,i,c}$ and $\mathbf{f}_{V,j,c}$ denote their respective descriptors for
evidence type $c$. The two values of $c\in\{P,C\}$ denote phase structure and contour geometry, respectively. Candidates are retrieved independently for each type of evidence based on descriptor similarity. The candidate set $\mathcal{C}_i$ is the union of the top $K$ valid candidates retrieved for each type. For a candidate correspondence $(i,j)$, structural compatibility is measured with a Gaussian kernel,
\begin{equation}
	K_{ij}^{c} = \exp\left( -\frac{\|\mathbf{f}_{T,i,c}-\mathbf{f}_{V,j,c}\|_2^2}{2\rho_c^2}\right),
	\label{eq:scale_compatibility}
\end{equation}
where $\rho_c$ is the compatibility bandwidth for evidence type $c$. Descriptor distance distributions differ between evidence types and vary with imaging conditions. The bandwidth is therefore estimated adaptively from the median nearest-neighbor descriptor distance,
\begin{equation}
	\rho_c = \alpha\operatorname{median}_{i} \left(\min_{j}\|\mathbf{f}_{T,i,c}-\mathbf{f}_{V,j,c}\|_2\right),
	\label{eq:adaptive_bandwidth}
\end{equation}
where nearest-neighbor distances are computed only between valid descriptors and $\alpha$ controls the rate of decay of the compatibility score. The bandwidth is adjusted to the distance statistics of each type of evidence for the current image pair. This reduces the influence of differences in descriptor distance scales on subsequent evidence fusion.

Structural compatibility measures local structural similarity. Match reliability also depends on the distribution of candidate responses and competition among candidates. As illustrated in Fig.~\ref{fig:motivation}(b), repetitive structures can introduce one-to-many ambiguities, and several keypoints may compete for the same match. The reliability of each type of structural evidence is therefore assessed in terms of forward discrimination and reverse competition.

Let $K_{i,(1)}^{c}$ and $K_{i,(2)}^{c}$ be the largest and second-largest valid compatibility scores, respectively, for evidence type $c$ in $\mathcal{C}_i$. The forward reliability weight is defined as
\begin{equation}
	w_i^{c}
	=
	1-\frac{K_{i,(2)}^{c}}
	{K_{i,(1)}^{c}+\varepsilon},
	\label{eq:forward_reliability}
\end{equation}
where $\varepsilon$ is a small constant for numerical stability. If fewer than two candidates are valid or the largest compatibility score falls below the numerical threshold, $w_i^{c}=0$ is used. A smaller relative difference between the two responses indicates lower discriminative reliability.

Let $\mathcal{R}_j^{c}$ denote the index set of TIR keypoints connected to $\mathbf{q}_j$ in the candidate graph for which evidence type $c$ is valid. The reverse competition weight is defined as
\begin{equation}
	r_{ij}^{c}
	=
	\left[
	1+
	\sum_{i'\in\mathcal{R}_j^{c}}
	\mathbb{I}(K_{i'j}^{c}>K_{ij}^{c})
	\right]^{-1},
	\label{eq:reverse_reliability}
\end{equation}
where $\mathbb{I}(\cdot)$ is the indicator function. This weight discounts structural compatibility according to the rank of the candidate correspondence among the candidates associated with the target keypoint.

Structural compatibility and the two reliability weights are combined to fuse the two types of structural evidence,
\begin{equation}
	S_{ij}
	=
	\frac{1}{|\mathcal{V}_{ij}|}
	\sum_{c\in\mathcal{V}_{ij}}
	K_{ij}^{c}w_i^{c}r_{ij}^{c},
	\label{eq:reliability_fusion}
\end{equation}
where $\mathcal{V}_{ij}$ is the set of valid evidence types for candidate correspondence $(i,j)$. If $\mathcal{V}_{ij}=\varnothing$, the score is set to $S_{ij}=0$.

The score in~\eqref{eq:reliability_fusion} accounts for structural compatibility, candidate discrimination, and competition. Normalization by the number of valid evidence types preserves the effect of the reliability discounts on the fused score. The contribution of each type of evidence thus adapts to local candidate relationships. The initial match set $\mathcal{M}$ contains only correspondences with a positive fused score that are uniquely optimal in both directions.

\subsection{Geometrically Constrained Dual-Kernel Residual Field Reconstruction}
\label{sec:residual_field}

The accuracy of a continuous geometric mapping depends on the localization accuracy and spatial distribution of discrete geometric observations. A global--local dual-kernel model is used to propagate sparse geometric information and compensate for spatially varying deformation locally. The long-range spatial influence of the TPS kernel guides observation refinement. The spatial decay of the Gaussian kernel is exploited to reconstruct the
continuous residual field.

The coordinates of the initial matches in $\mathcal{M}$ are converted back to the original image coordinate systems of the two modalities. The initial global similarity transformation $\mathcal{T}_0(\mathbf{p})=\mathbf{A}_0\mathbf{p}+\mathbf{t}_0$ is estimated using M-estimator sample consensus (MSAC). Spatially balanced selection yields a set of geometric inliers $\mathcal{M}_0$ with broad spatial coverage. Additional structural points are selected based on local structural energy in the TIR image and interpoint distance constraints to extend the spatial support of the observations.

The initial similarity transformation may not fully account for local misalignment at the additional structural points. A coarse residual field is therefore fitted to the residual observations $\mathbf{q}_i-\mathcal{T}_0(\mathbf{p}_i)$ in $\mathcal{M}_0$ using a regularized TPS~\cite{bookstein1989principal}. The field is used to predict the search center for each additional structural point,
\begin{equation}
	\begin{aligned}
		\mathbf{q}^{(0)}(\mathbf{p})
		={}\mathcal{T}_0(\mathbf{p})
		+\gamma_0\Bigg[
		\mathbf{B}_0^{\mathrm T}
		\begin{bmatrix}
			1\\
			\mathbf{z}
		\end{bmatrix} + \sum_{i=1}^{N_0}
		\phi_{\mathrm{TPS}}
		\left(\|\mathbf{z}-\mathbf{z}_i\|_2\right)
		\boldsymbol{\beta}_i
		\Bigg],
	\end{aligned}
	\label{eq:residual_guided_initialization}
\end{equation}
where $\mathbf{z}=(\mathbf{p}-\mathbf{1})/L$ denotes the normalized TIR coordinates, $L=\max(H_T-1,W_T-1)$, and $N_0$ is the number of selected geometric inliers. The affine and kernel coefficients are denoted by $\mathbf{B}_0$ and $\boldsymbol{\beta}_i$, respectively, and $\phi_{\mathrm{TPS}}(r)=r^2\log(r^2+\varepsilon)$. The indicator $\gamma_0\in\{0,1\}$ specifies whether the coarse residual field is geometrically valid. If the displacement magnitude and relative Jacobian determinant satisfy their respective constraints at the sampled locations, $\gamma_0=1$. Otherwise, $\gamma_0=0$. For existing matches, the initial correspondence locations are retained as the search centers.

The long-range spatial influence of the TPS kernel allows local residual information to be propagated from existing observations to the additional structural points. The resulting predictions provide a geometric prior for local correspondence refinement at native resolution.

To reduce the effects of edge polarity and spatial sampling differences on localization, a double-angle gradient feature $\boldsymbol{\psi}_m=a_m[\cos(2\theta_m),\sin(2\theta_m)]^{\mathrm T}$ is constructed at native resolution. Here, $\theta_m$ is the gradient orientation, and $a_m$ is the square root of the clipped, normalized gradient magnitude. The linear component $\mathbf{A}_0$ of the initial similarity transformation is used to express the VIS gradient orientations in the TIR coordinate system. Local features are sampled at $\mathbf{p}+\mathbf{u}$ and $\mathbf{q}+\mathbf{A}_0\mathbf{u}$ to form the template vectors $\mathbf{v}_T(\mathbf{p})$ and $\mathbf{v}_V(\mathbf{q})$, respectively, where $\mathbf{u}$ is a discrete sampling offset in the TIR template.

Within a neighborhood of the search center, the correspondence location is refined using a polarity-invariant measure of structural similarity,
\begin{equation}
	S_{\mathrm{loc}}(\mathbf{p},\mathbf{q})
		=
		\frac{
			\mathbf{v}_T(\mathbf{p})^{\mathrm T}
			\mathbf{v}_V(\mathbf{q})
		}{
			\|\mathbf{v}_T(\mathbf{p})\|_2
			\|\mathbf{v}_V(\mathbf{q})\|_2+\varepsilon
		}, \quad
		\mathbf{q}^{*} =
		\arg\max_{\mathbf{q}\in\mathcal{Q}(\mathbf{q}^{(0)})}
		S_{\mathrm{loc}}(\mathbf{p},\mathbf{q}),
	\label{eq:local_similarity}
\end{equation}
where $\mathcal{Q}(\mathbf{q}^{(0)})$ is the set of candidate locations generated by a local coarse-to-fine search over multiple peaks. Subpixel refinement is performed using a second-order approximation of the local matching cost $1-S_{\mathrm{loc}}$. Reliable correspondences are selected based on response strength, the margin between competing peaks, local curvature, and forward--backward positional consistency. This yields the refined
geometric observation set $\widehat{\mathcal{M}}=\{(\mathbf{p}_i,\widehat{\mathbf{q}}_i)\}_{i=1}^{N}$. The inverse curvature of the local cost also provides a relative measure of localization uncertainty for the residual observations.

Residual propagation and observation refinement convert the initial sparse structural correspondences into geometric observations at native resolution. These observations are used for subsequent reliability-weighted Gaussian residual field reconstruction.

Coarse residual propagation and local correspondence refinement improve the spatial coverage of $\widehat{\mathcal{M}}$. The global similarity transformation is reestimated from the refined geometric observations. Its reliability is assessed using the initial geometric consensus and holdout validation with a spatial buffer. The reestimated transformation $\mathcal{T}_g(\mathbf{p})=\mathbf{A}\mathbf{p}+\mathbf{t}$ is adopted if it improves
prediction accuracy on the held-out observations and satisfies the tolerance criterion for the initial geometric consensus. Otherwise, the initial transformation $\mathcal{T}_0$ is retained. The residual observation relative to the resulting global similarity
transformation is defined as $\mathbf{e}_i=\widehat{\mathbf{q}}_i-\mathcal{T}_g(\mathbf{p}_i)$.

Coarse residual propagation relies on long-range spatial relationships. Fine residual field reconstruction must limit the spatial propagation of local observation errors. To this end, the continuous residual field is represented using a spatially decaying Gaussian kernel,
\begin{equation}
	\mathbf{d}(\mathbf{p})
	=
	\sum_{i=1}^{N}
	k_h(\mathbf{z},\mathbf{z}_i)\mathbf{u}_i,
	\quad
	k_h(\mathbf{z},\mathbf{z}_i)
	=
	\exp\left(
	-\frac{\|\mathbf{z}-\mathbf{z}_i\|_2^2}{2h^2}
	\right),
	\label{eq:gaussian_residual_field}
\end{equation}
where $\mathbf{u}_i\in\mathbb{R}^2$ is a kernel coefficient to be estimated and $h$ is the Gaussian kernel bandwidth in the normalized coordinate domain. The local observations and their kernel responses jointly determine the spatial distribution of the field, concentrating geometric compensation near the observations.

The refined geometric observations may still contain localization errors and incorrect correspondences. Their reliability is assessed from both neighborhood consistency and agreement with the fitted model. Let $\mathcal{N}_i$ denote the indices of the nearest neighbors of observation point $\mathbf{p}_i$ within a bounded spatial neighborhood. The local residual is predicted by the componentwise median of the neighboring residuals. The
neighborhood consistency weight is defined as
\begin{equation}
	c_i=\left[1+\frac{\left\|\mathbf{e}_i-\operatorname{median}_{j\in\mathcal{N}_i}
			(\mathbf{e}_j)\right\|_2^2}{\tau^2}\right]^{-1},
	\label{eq:neighborhood_reliability}
\end{equation}
where
$\tau=\max\left\{\tau_{\min},\alpha_n\operatorname{median}_{i\in\mathcal{I}}\left(\left\|\mathbf{e}_i-\operatorname{median}_{j\in\mathcal{N}_i}(\mathbf{e}_j)\right\|_2\right)\right\}$. Here, $\mathcal{I}$ indexes the observations with sufficient neighborhood support, $\tau_{\min}$ is the lower bound on the robust scale, and $\alpha_n$ is a scale factor. Vector medians are computed componentwise. If an observation has insufficient neighborhood support or too few valid neighborhood predictions are available, the corresponding weight is set to $c_i=1$. The contribution of each observation to the continuous residual field is thus adjusted according to its deviation from the neighborhood prediction.

Let $\mathbf{K}\in\mathbb{R}^{N\times N}$ be the Gaussian kernel matrix with entries $K_{ij}=k_h(\mathbf{z}_i,\mathbf{z}_j)$. Let $\mathbf{U}\in\mathbb{R}^{N\times 2}$ and $\mathbf{E}\in\mathbb{R}^{N\times 2}$ denote the matrices of kernel coefficients and residual observations, respectively. The neighborhood consistency prior and the Huber loss are combined in the following reliability-weighted reconstruction objective:
\begin{equation}
	\min_{\mathbf{U}}\quad
	\sum_{i=1}^{N}
	c_i\mathcal{L}_{\delta}
	\left(
	\|(\mathbf{K}\mathbf{U}-\mathbf{E})_{i,:}\|_2
	\right)
	+
	\frac{\lambda}{2}
	\operatorname{tr}
	\left(\mathbf{U}^{\mathrm T}\mathbf{K}\mathbf{U}\right),
	\label{eq:robust_rbf_objective}
\end{equation}
where $\lambda$ is the regularization parameter in the kernel space and $\mathcal{L}_{\delta}$ is the Huber loss with transition threshold $\delta$. The inverse curvature of the local matching cost is used as a proxy for relative localization uncertainty. Scale normalization and eigenvalue clipping yield a common uncertainty scale for the image pair, from which $\delta$ is determined.

The optimization problem in~\eqref{eq:robust_rbf_objective} is solved by iteratively reweighted least squares (IRLS). Let $r_i^{(t)}=\|(\mathbf{K}\mathbf{U}^{(t)}-\mathbf{E})_{i,:}\|_2$ denote the fitting error at iteration $t$. Combining the neighborhood consistency weights with the robust Huber weights yields the following update for the kernel coefficients:
\begin{equation}
    \left[\mathbf{K}+\lambda(\mathbf{W}^{(t)})^{-1}\right]\mathbf{U}^{(t+1)}=\mathbf{E},
	\label{eq:irls_update}
\end{equation}
where $\mathbf{W}^{(t)}=\operatorname{diag}\left(\max(c_iw_i^{(t)},w_{\min})\right)$, $w_i^{(t)}=\min\left(1,\frac{\delta}{\max(r_i^{(t)},\varepsilon)}\right)$, and $w_{\min}$ is the minimum weight used for numerical stability. The neighborhood consistency weights characterize the local spatial reliability of the residual observations. The Huber weights are updated adaptively from the current fitting errors. Together, these weights regulate the contribution of each observation to continuous residual field reconstruction.

In the dual-kernel model, the coarse residual field guides the acquisition of geometric observations through long-range propagation. The fine residual field provides local geometric compensation through reliability weighting and a spatially decaying kernel. A continuous residual field is thereby reconstructed from sparse structural correspondences.

The geometric plausibility of local compensation depends on both the flexibility of the residual field and the reliability of the observations. Direct application of the reconstructed field can cause excessive displacement and implausible local area changes in regions with noisy observations or limited spatial support. The shrinkage coefficient $\eta$ in~\eqref{eq:overall_mapping} is therefore determined adaptively using residual energy
analysis and analytical geometric constraints.

The residual field is assumed to be approximately smooth locally, and the observation noise is assumed to be independent and identically distributed with a zero-mean isotropic Gaussian distribution. Under these assumptions, differences between spatially adjacent residuals can be used to estimate the relative noise level. Let $\mathcal{P}$ be the set of distinct nearest-neighbor observation pairs that satisfy the spatial distance constraint. An
SNR-based upper bound on the shrinkage coefficient is defined by comparing neighboring residual differences with the total residual energy,
\begin{equation}
	\eta_{\mathrm{snr}}=\left[1-
	\frac{N\operatorname{median}_{(i,j)\in\mathcal{P}}\|\mathbf{e}_i-\mathbf{e}_j\|_2^2}{
		2\log2\displaystyle\sum_{i=1}^{N}\|\mathbf{e}_i\|_2^2}
	\right]_0^1,
	\label{eq:snr_contraction}
\end{equation}
where the factor $2\log 2$ follows from the relationship between the median squared norm of the difference between two independent two-dimensional Gaussian noise vectors and the noise energy at a single point. Here, $N$ is the number of residual observations and $[x]_0^1=\min(1,\max(0,x))$. Neighboring residual differences in the numerator are used to estimate the observation noise energy. The sum of squared residual norms in the denominator measures the total residual energy. A higher fraction of signal energy permits greater local geometric compensation. As the estimated noise fraction increases, the upper bound on the shrinkage coefficient decreases. If too few valid neighboring pairs are available or the
total residual energy is degenerate, $\eta_{\mathrm{snr}}=0$ is used.

In addition to the residual energy constraint, the local geometry of the continuous mapping is considered. From~\eqref{eq:gaussian_residual_field}, the Jacobian matrix of the residual field with respect to the original TIR coordinates is obtained analytically as
\begin{equation}
	\nabla_{\mathbf{p}}\mathbf{d}(\mathbf{p})
	=
	-\frac{1}{h^2L}
	\sum_{i=1}^{N}
	k_h(\mathbf{z},\mathbf{z}_i)
	\mathbf{u}_i
	(\mathbf{z}-\mathbf{z}_i)^{\mathrm T}.
	\label{eq:analytic_jacobian}
\end{equation}

The global similarity transformation accounts for the overall scale difference between modalities. Local area change is therefore measured relative to this transformation. Let $\mathbf{B}(\mathbf{p})=\mathbf{A}^{-1}\nabla_{\mathbf{p}}\mathbf{d}(\mathbf{p})$. Expansion of the determinant of a two-dimensional matrix gives
\begin{equation}
	\begin{aligned}
		J_{\eta}(\mathbf{p})
		&=
		\frac{
			\det\left(
			\mathbf{A}
			+\eta\nabla_{\mathbf{p}}\mathbf{d}(\mathbf{p})
			\right)
		}{\det(\mathbf{A})}\\
		&=
		\det\left(\mathbf{I}_2+\eta\mathbf{B}(\mathbf{p})\right)\\
		&=
		1+\eta\operatorname{tr}(\mathbf{B}(\mathbf{p}))
		+\eta^2\det(\mathbf{B}(\mathbf{p})).
	\end{aligned}
	\label{eq:relative_jacobian}
\end{equation}

Equation~\eqref{eq:relative_jacobian} establishes an analytical quadratic relationship between the shrinkage coefficient and the relative local area change. For a given residual field, spatial derivatives need to be computed only once to evaluate local geometric changes at different shrinkage coefficients. This relationship provides an analytical basis for adapting the magnitude of residual compensation.

Let $\mathcal{G}$ denote the set of sample locations at which the geometric constraints are checked. The shrinkage coefficient is selected subject to constraints on residual energy, displacement magnitude, and local area change,
\begin{equation}
	\begin{aligned}
		\eta^{*}
		&=
		\max_{\eta\in\mathcal{S}}\ \eta,\\
		\mathrm{s.t.}\quad
		&0\leq\eta\leq\eta_{\mathrm{snr}},\\
		&\eta\|\mathbf{d}(\mathbf{p})\|_2
		\leq D_{\max},
		\quad\forall\mathbf{p}\in\mathcal{G},\\
		&J_{\min}\leq J_{\eta}(\mathbf{p})
		\leq J_{\max},
		\quad\forall\mathbf{p}\in\mathcal{G},
	\end{aligned}
	\label{eq:geometric_constraints}
\end{equation}
where $D_{\max}$ is the maximum allowable residual displacement, which depends on the VIS image resolution. The lower and upper bounds on the relative local area change are denoted by $J_{\min}>0$ and $J_{\max}$, respectively. The finite candidate set $\mathcal{S}$ is constructed using a prescribed step size and the feasible upper bound. The displacement and residual energy constraints yield the upper bound $\eta_{\mathrm{cap}}=\min(\eta_{\mathrm{snr}},D_{\max}/\max_{\mathbf{p}\in\mathcal{G}}\|\mathbf{d}(\mathbf{p})\|_2)$.
The candidates are checked in descending order using~\eqref{eq:relative_jacobian} to select the largest candidate that satisfies all constraints at the sampled locations.

The geometric constraints are checked on the integer pixel grid of the original TIR image. An additional uniform sampling grid is used to evaluate local geometric changes at noninteger pixel locations. If a constraint is violated at any additional sample location, the residual field is further shrunk using the combined set of sample locations. These constraints limit orientation reversals and excessive area changes at the sampled locations.

Finally, the reconstructed continuous residual field and the shrinkage coefficient $\eta^{*}$ are substituted into~\eqref{eq:overall_mapping} to obtain the continuous cross-modal mapping. The registered image is generated by resampling the VIS image onto the original TIR pixel grid using bilinear interpolation.

\section{Experiments}
\label{sec:experiments}

The registration accuracy and computational efficiency of SE-RFR were evaluated on two public datasets and two datasets acquired in wetlands. The effects of structural evidence fusion, dual-kernel residual field modeling, and geometrically constrained shrinkage were examined separately.

\subsection{Datasets and Evaluation Metrics}
\label{sec:datasets}

A total of 170 TIR--VIS image pairs from four datasets were used for evaluation. The two public datasets were the Real-World Infrared and Visible Image Registration (RIVIR) dataset and the Unmanned Aerial Vehicle Thermal Infrared and Visible (UAV-TIRVis) dataset. The two wetland datasets were Self-collected-I and Self-collected-II. In most of these datasets, the TIR and VIS images differ in both spatial resolution and FOV.

RIVIR~\cite{liu2026urmif} was acquired with a FLIR T1050sc dual-spectrum camera. The first 50 image pairs were selected. Both the TIR and VIS images used in the experiments had a resolution of $1024\times768$. Registration accuracy was evaluated using the dense reference displacement fields supplied with the dataset. UAV-TIRVis~\cite{vasile2025uav} was acquired with a DJI Mavic 3T unmanned aerial vehicle. The TIR and VIS resolutions were $640\times512$ and $4000\times3000$, respectively. After pairs with severe geometric distortion were excluded, 50 image pairs were selected. Registration accuracy was evaluated using the 3197 manually annotated point correspondences provided with the dataset.

\begin{figure}[!tb]
	\centering
	\includegraphics[width=0.8\linewidth]{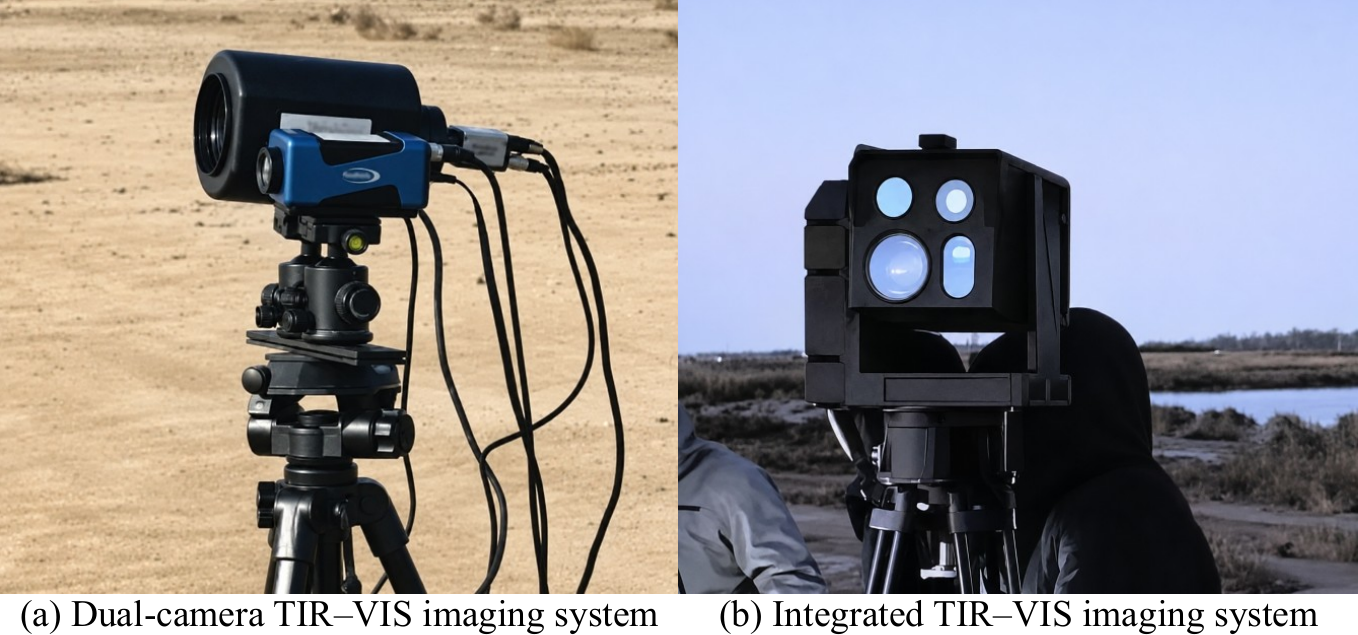}
	\caption{Equipment used for thermal infrared and visible
		image acquisition in wetlands.}
	\label{fig:wetland}
\end{figure}

Self-collected-I and Self-collected-II were acquired in wetlands and contain 20 and 50 image pairs, respectively. The acquisition equipment is shown in Fig.~\ref{fig:wetland}. A dual-spectrum system with separate imaging units was used for Self-collected-I, with TIR and VIS resolutions of $640\times512$ and $2592\times2048$, respectively. An integrated dual-spectrum system was used for Self-collected-II, with corresponding resolutions of $640\times512$ and $1920\times1088$. Weakly textured regions such as water surfaces offer few common structures for localization. Similar vegetation contours can also introduce ambiguities in cross-modal matching. For each image pair in the two wetland datasets, 15 point correspondences were manually annotated to evaluate registration accuracy in natural scenes.

All localization errors are measured in the original VIS image coordinate system and expressed in VIS pixels (VIS px). When matching is performed on resized images, the estimated mapping must be converted back to the original coordinate systems. Let image pair $i$ contain $n_i$ reference correspondences $(\mathbf p_{ij},\mathbf q_{ij})$, with the two points specified in the TIR and VIS images, respectively. Each TIR reference point is
projected onto the VIS image using the estimated mapping $\mathcal T_i$. The Euclidean localization error is $e_{ij}=\|\mathcal T_i(\mathbf p_{ij})-\mathbf q_{ij}\|_2$, and the median error for the pair is $m_i=\operatorname{median}_{j}e_{ij}$. Let $M$ be the number of image pairs and $D_i=\sqrt{W_{V,i}^{2}+H_{V,i}^{2}}$ be the diagonal length of the $i$th VIS image. The dataset-level median error (ME) and normalized median error (NME) are defined, respectively, as
\begin{equation}
	\mathrm{ME}=\operatorname{median}_{i}m_i,\qquad
	\mathrm{NME}=100\operatorname{median}_{i}\frac{m_i}{D_i}.
	\label{eq:exp-me}
\end{equation}

The percentage of correct keypoints (PCK) and the registration success rate (SR) are
computed to distinguish localization accuracy at individual reference points from
registration success at the image-pair level. For a threshold $t$ in VIS pixels, these
metrics are defined as
\begin{equation}
	\begin{aligned}
		\mathrm{PCK}_{t}&=\frac{100}{M}\sum_{i=1}^{M}
		\frac{1}{n_i}\sum_{j=1}^{n_i}\mathbb I(e_{ij}\leq t),\\
		\mathrm{SR}_{t}&=\frac{100}{M}\sum_{i=1}^{M}\mathbb I(m_i<t).
	\end{aligned}
	\label{eq:exp-rates}
\end{equation}
The reported metrics are $\mathrm{PCK}_{20}$, and $\mathrm{SR}_{20}$. NME, PCK, and SR are expressed as percentages. Each image pair receives equal weight so that densely annotated pairs do not dominate the statistics. For RIVIR, the mean endpoint error (MeanEPE) is also reported to reflect the influence of large errors. It is calculated as the arithmetic mean of the mean localization errors of the individual image pairs. Pairs for which no valid transformation is obtained are counted as registration failures and assigned an error of positive infinity and a PCK of zero.

For datasets evaluated using discrete landmarks, the peripheral median error (OuterME) is also computed. Reference points are ranked by their distance from the image center in normalized TIR coordinates. For each pair, the median localization error is computed over the $\lceil n_i/2\rceil$ reference points farthest from the image center. The median of these errors across image pairs measures registration accuracy in the image periphery.

\subsection{Implementation Details}

SE-RFR was implemented in MATLAB R2023a. The experiments were conducted on a Windows 11 system with an Intel Core i7-14700HX processor and 32~GB of memory. For structural evidence matching, eight orientations and three radial frequencies $\{0.32,0.16,0.08\}$ were used to characterize phase structure. The top eight valid candidates were retained for each type of evidence. The scale factor $\alpha$ for adaptive compatibility was set to 0.25, and the MSAC inlier distance threshold was set to 30 VIS pixels.

For geometric observation refinement, the TIR image was divided into an $8\times8$ grid. Up to eight inliers were retained and up to four structural points were added per cell. The local matching template size was $11\times11$, and the search radius was 32 VIS pixels. For residual field reconstruction, both the coarse and fine regularization coefficients were set to 0.1. The Gaussian kernel bandwidth for the fine field was set to 0.16 in normalized coordinates. The scale factor $\alpha_n$ for deviations from the neighborhood prediction was set to 1.5. Residual displacements were limited to $2\%$ of the VIS image diagonal, and the allowable range of the relative Jacobian determinant was $[0.2,5]$.

\subsection{Comparison With Existing Methods}
\label{sec:comparison}

To evaluate performance under different imaging conditions, SE-RFR was compared with representative multimodal image matching methods and methods designed for TIR--VIS registration. The six methods were 3MRS~\cite{fan2022three}, RIFT2~\cite{li2023rift2}, SRIF~\cite{li2023multimodal}, POS-GIFT~\cite{hou2024pos}, WSSF~\cite{wssf2024}, and HIMO~\cite{gao2026himo}. Similarity transformations were estimated for 3MRS, RIFT2, SRIF, and POS-GIFT. For WSSF, an affine transformation was estimated using fast sample consensus (FSC). For HIMO, the affine transformation was reestimated. The same image pairs, reference correspondences, and evaluation protocol were used for all methods. Table~\ref{tab:registration_comparison} summarizes the quantitative results on the four datasets. In addition to the common metrics, MeanEPE was computed from dense reference correspondences on RIVIR to assess dense registration accuracy. OuterME was computed from discrete landmarks on the other three datasets to assess peripheral registration accuracy.

\begin{table*}[!t]
	\centering
	\caption{Quantitative comparison of registration performance on four datasets. The best and second-best results are highlighted in bold and underlined, respectively. $\uparrow$ and $\downarrow$ indicate that higher and lower values are preferred, respectively.}
	\label{tab:registration_comparison}
	\small
	\setlength{\tabcolsep}{4pt}
	\renewcommand{\arraystretch}{1.15}
	\begin{tabular*}{\textwidth}
		{@{\extracolsep{\fill}}cl*{7}{c}@{}}
		\toprule
		Dataset & Metric
		& 3MRS & RIFT2 & SRIF
		& POS-GIFT & WSSF & HIMO & SE-RFR \\
		\midrule

		\datasetname{RIVIR}
		& ME (px) $\downarrow$
		& 6.16 & 5.72 & 8.69 & \underline{4.05}
		& 4.16 & \textbf{4.02} & 4.28 \\

		& NME (\%) $\downarrow$
		& 0.481 & 0.447 & 0.679 & \underline{0.316}
		& 0.325 & \textbf{0.314} & 0.335 \\

		& MeanEPE (px) $\downarrow$
		& 16.06 & $\infty$ & $\infty$ & \textbf{5.75}
		& 6.97 & $\infty$ & \underline{6.17} \\

		& PCK$_{20}$ (\%) $\uparrow$
		& 90.41 & 82.21 & 56.52 & \textbf{97.02}
		& 94.25 & 89.63 & \underline{96.57} \\

		& SR$_{20}$ (\%) $\uparrow$
		& 92 & 84 & 58 & \underline{98}
		& \underline{98} & 90 & \textbf{100} \\

		& Time (s) $\downarrow$
		& \textbf{3.71} & 23.85 & \underline{5.45}
		& 25.82 & 25.20 & 26.70 & 10.72 \\
		\midrule

		\datasetname{UAV-TIRVis}
		& ME (px) $\downarrow$
		& 34.55 & 38.57 & 25.35 & 20.87
		& 25.36 & \underline{20.83} & \textbf{8.64} \\

		& NME (\%) $\downarrow$
		& 0.691 & 0.771 & 0.507 & 0.417
		& 0.507 & \underline{0.417} & \textbf{0.173} \\

		& OuterME (px) $\downarrow$
		& 41.15 & 56.25 & 53.83 & 51.60
		& 44.45 & \underline{40.03} & \textbf{20.67} \\

		& PCK$_{20}$ (\%) $\uparrow$
		& 26.09 & 21.61 & 34.25 & \underline{47.37}
		& 36.57 & 43.79 & \textbf{69.73} \\

		& SR$_{20}$ (\%) $\uparrow$
		& 14 & 10 & 22 & 42
		& 24 & \underline{44} & \textbf{92} \\

		& Time (s) $\downarrow$
		& \textbf{2.25} & 9.55 & 6.50
		& 20.22 & 15.76 & 68.84 & \underline{4.39} \\
		\midrule

		\datasetname{Self-collected-I}
		& ME (px) $\downarrow$
		& 20.10 & 26.36 & 13.42 & 12.87
		& 13.84 & \underline{11.99} & \textbf{9.35} \\

		& NME (\%) $\downarrow$
		& 0.609 & 0.798 & 0.406 & 0.390
		& 0.419 & \underline{0.363} & \textbf{0.283} \\

		& OuterME (px) $\downarrow$
		& 19.32 & 30.81 & 15.16 & 15.86
		& 15.33 & \underline{12.29} & \textbf{8.79} \\

		& PCK$_{20}$ (\%) $\uparrow$
		& 50.33 & 43.67 & 58.00 & 61.00
		& 60.67 & \underline{68.00} & \textbf{84.33} \\

		& SR$_{20}$ (\%) $\uparrow$
		& 50 & 45 & 60 & 70
		& 65 & \underline{80} & \textbf{100} \\

		& Time (s) $\downarrow$
		& \textbf{2.25} & 14.22 & 4.37
		& 17.95 & 15.22 & 57.16 & \underline{2.87} \\
		\midrule

		\datasetname{Self-collected-II}
		& ME (px) $\downarrow$
		& 122.99 & 63.27 & 8.02 & 7.03
		& 7.18 & \underline{6.42} & \textbf{5.04} \\

		& NME (\%) $\downarrow$
		& 5.573 & 2.867 & 0.363 & 0.318
		& 0.325 & \underline{0.291} & \textbf{0.228} \\

		& OuterME (px) $\downarrow$
		& 123.17 & 47.77 & 9.69 & \underline{7.43}
		& 7.69 & 7.46 & \textbf{5.70} \\

		& PCK$_{20}$ (\%) $\uparrow$
		& 39.20 & 37.20 & 61.73 & \underline{87.20}
		& 84.80 & 76.93 & \textbf{95.73} \\

		& SR$_{20}$ (\%) $\uparrow$
		& 40 & 42 & 64 & \underline{90}
		& 88 & 82 & \textbf{100} \\

		& Time (s) $\downarrow$
		& \textbf{1.85} & 7.96 & 4.31
		& 14.98 & 13.81 & 57.21 & \underline{3.64} \\
		\bottomrule
	\end{tabular*}
	\par\smallskip
	\begin{minipage}{\textwidth}
		\footnotesize
		\textit{Note:} Pixel-based errors are measured in the original visible image coordinate system. Both PCK$_{20}$ and SR$_{20}$ use an error threshold of 20 pixels. MeanEPE is reported for dense correspondences, whereas OuterME evaluates registration accuracy at peripheral landmarks. $\infty$ indicates non-finite mean endpoint errors. Rankings are determined before rounding.
	\end{minipage}
\end{table*}

On RIVIR, SE-RFR achieved an ME of 4.28 pixels and a MeanEPE of 6.17 pixels. Its $\mathrm{PCK}_{20}$ and $\mathrm{SR}_{20}$ were $96.57\%$ and $100\%$, respectively. Although its ME was higher than those of HIMO, POS-GIFT, and WSSF, SE-RFR ranked second only to POS-GIFT in both MeanEPE and $\mathrm{PCK}_{20}$ and achieved the highest $\mathrm{SR}_{20}$. The limited gain on RIVIR is consistent with its homography-based reference mappings. Under these conditions, a global geometric model can describe the spatial correspondences well, leaving relatively little room for improvement through nonlinear residual field reconstruction.

On UAV-TIRVis, relative to the best comparison method for each metric, ME was reduced by $58.54\%$, and $\mathrm{PCK}_{20}$ and $\mathrm{SR}_{20}$ increased by 22.36 and 48 percentage points, respectively. OuterME decreased from 40.03 to 20.67 pixels, a reduction of $48.36\%$. These results indicate that
SE-RFR can improve overall registration accuracy and success rates while reducing peripheral localization errors when resolution differences are substantial and spatial correspondences are complex.

On Self-collected-I and Self-collected-II, SE-RFR achieved ME values of 9.35 and 5.04 pixels, respectively. Compared with the best-performing baseline for each dataset and metric, SE-RFR reduced ME by $22.05\%$ and $21.51\%$ and OuterME by $28.47\%$ and $23.25\%$, respectively. Although $\mathrm{SR}_{20}$ reached $100\%$ on both datasets, $\mathrm{PCK}_{20}$ differed between Self-collected-I ($84.33\%$) and Self-collected-II ($95.73\%$), indicating variations in local registration accuracy despite successful registration of all image pairs. These results demonstrate the applicability of SE-RFR across the dual-spectrum imaging systems and field conditions evaluated.

The runtime of SE-RFR ranged from 2.87 to 10.72~s across the four datasets. On RIVIR, SE-RFR required $58.48\%$ less computation time than POS-GIFT while achieving comparable registration accuracy. On UAV-TIRVis, Self-collected-I, and Self-collected-II, only 3MRS had a shorter runtime than SE-RFR. Compared with the more computationally demanding POS-GIFT, WSSF, and HIMO, SE-RFR improved registration accuracy in real imaging scenarios while maintaining computational efficiency.

Overall, SE-RFR achieved registration accuracy comparable to that of existing methods for images of equal resolution. Its main advantages were observed in real scenes with substantial resolution differences. Across the three cross-resolution datasets, ME decreased by $21.51\%$--$58.54\%$ and OuterME by $23.25\%$--$48.36\%$. These results indicate improvements in registration success and peripheral localization accuracy.

\begin{figure*}[!t]
	\centering
	\includegraphics[width=0.8\textwidth]{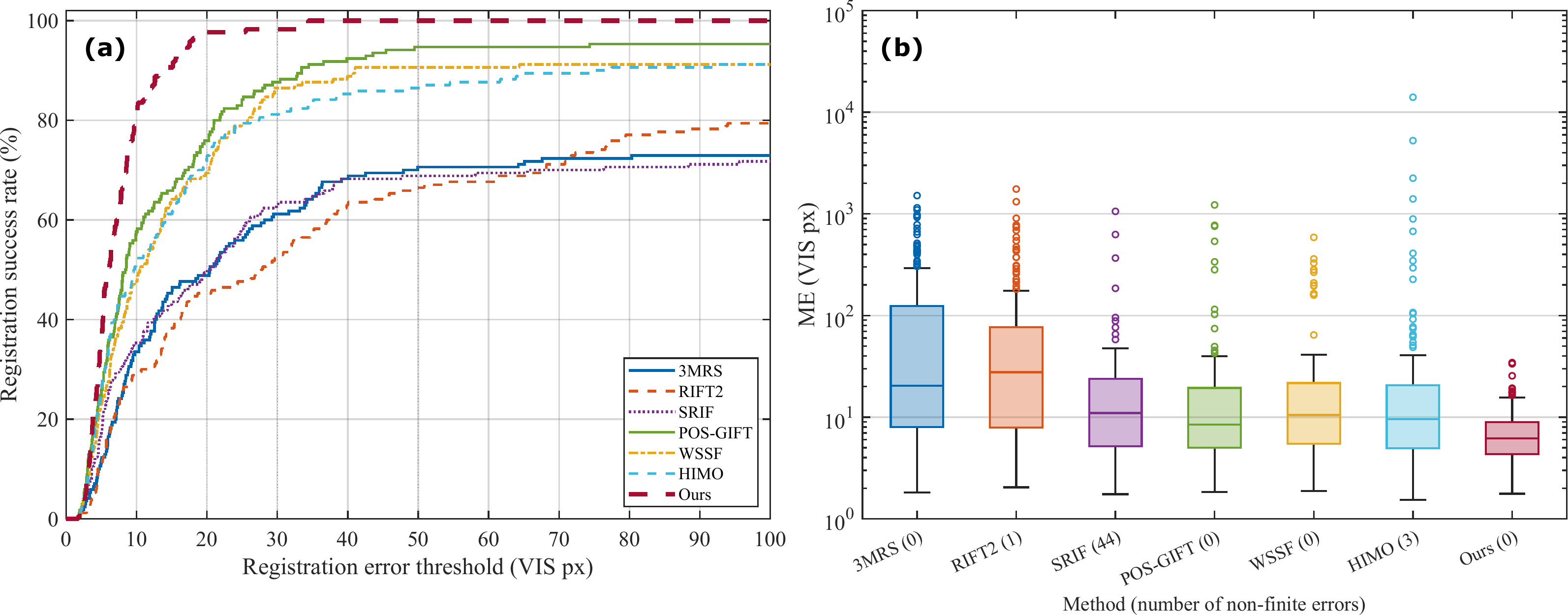}
	\caption{Registration success rates and error distributions over all 170 image pairs from the four datasets. (a) Registration success rates at different error thresholds. (b) Box plots of per-image-pair median errors on a logarithmic scale. The numbers in parentheses indicate the number of non-finite errors, which are excluded from the box plots but counted as registration failures in (a). All errors are measured in the original visible image coordinate system.}
	\label{fig:curves}
\end{figure*}

To assess performance at different error tolerances, registration success rates and error distributions for all 170 test pairs are presented in Fig.~\ref{fig:curves}. As shown in Fig.~\ref{fig:curves}(a), SE-RFR achieved success rates of $80.59\%$ and $97.65\%$ at thresholds of 10 and 20 pixels, respectively. These rates exceeded those of POS-GIFT, the best comparison method, by 22.94 and 21.76 percentage points, respectively. At a threshold of 35 pixels, the success rate of SE-RFR reached $100\%$.

As shown in Fig.~\ref{fig:curves}(b), the registration errors of SE-RFR had a relatively low median and a narrow interquartile range. Finite errors were obtained for all test pairs, with a maximum per-pair median error of 34.41 pixels. Several comparison methods produced large outliers or nonfinite errors. These results demonstrate the accuracy and stability of SE-RFR under the imaging conditions tested.

\begin{figure*}[!tb]
	\centering
	\includegraphics[width=\textwidth]{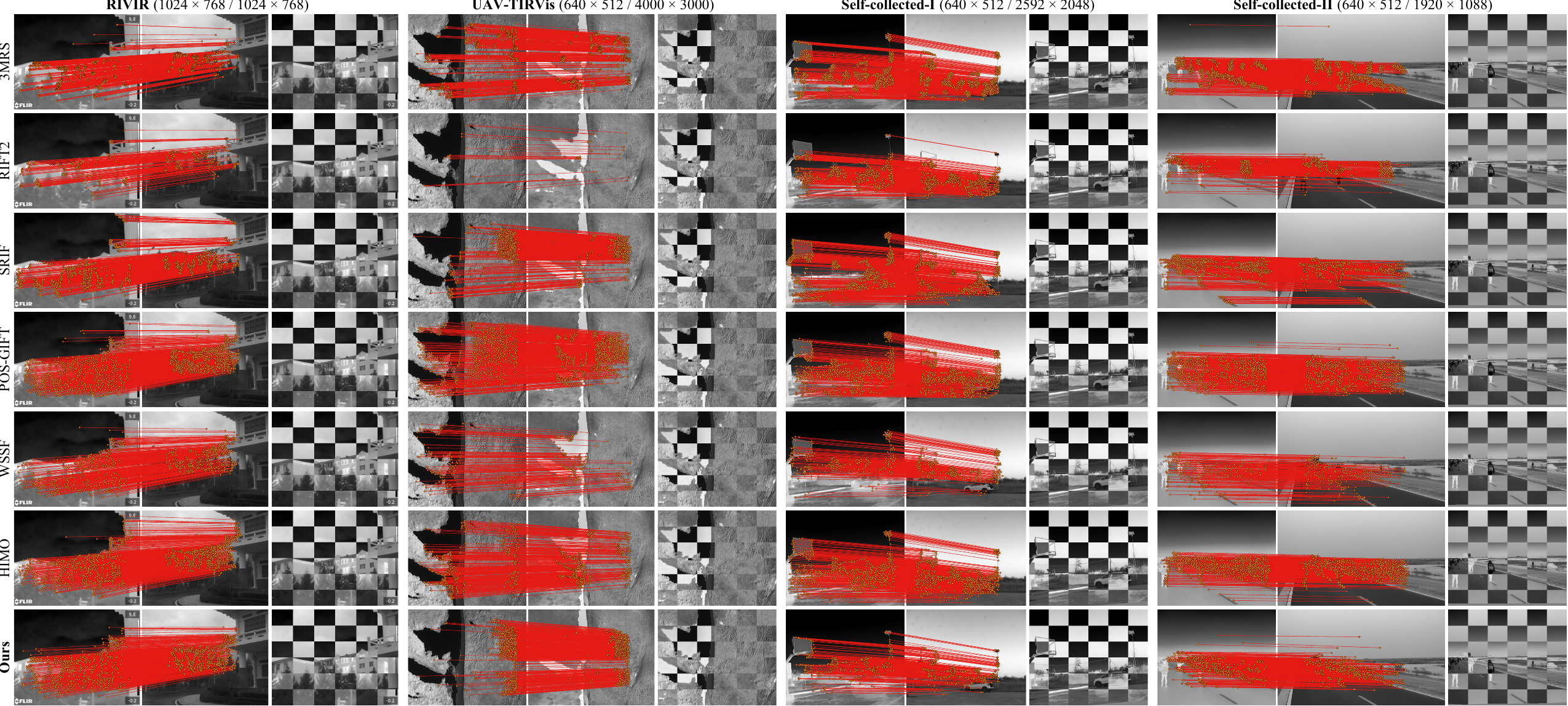}
	\caption{Qualitative comparison of registration results
		on four datasets. Each group shows feature correspondences (left) and the corresponding checkerboard registration result (right). The original resolutions of the thermal infrared and visible images are indicated in parentheses.
		For each scene, the same display range and checkerboard partition are used across all methods.}
	\label{fig:exp-qual}
\end{figure*}

Fig.~\ref{fig:exp-qual} shows the feature correspondences and checkerboard registration results of each method for representative scenes from the four datasets. On RIVIR, the two modalities have the same spatial resolution, and most methods achieved good structural alignment. On the other three datasets, differences in spatial sampling, local structural ambiguities, and spatially varying deformation led to varying degrees of error in matching
common structures and aligning local contours for several comparison methods. SE-RFR achieved better local structural alignment in the cross-resolution scenes shown, consistent with the quantitative results in Table~\ref{tab:registration_comparison}.

\subsection{Ablation Study}

\subsubsection{Front-End Ablation}
The effects of structural descriptors and fusion strategies were evaluated with the back-end geometric estimation and residual field reconstruction procedures held fixed. Five configurations were compared, namely, the phase descriptor alone, the contour descriptor alone, descriptor concatenation, equal-weight evidence fusion, and the proposed reliability-guided evidence fusion. The results are reported in Table~\ref{tab:exp-front}.

The contour descriptor alone outperformed the phase descriptor alone on all four datasets, indicating that contour geometry provided stable cross-modal matching in the scenes tested. Relative to the contour descriptor alone, direct concatenation of the two descriptors reduced ME and increased $\mathrm{PCK}_{20}$ on RIVIR, UAV-TIRVis, and Self-collected-I. These results suggest that phase structure and contour geometry provide complementary information. However, neither descriptor concatenation nor equal-weight evidence fusion consistently improved registration across all four datasets. This variation indicates that simple fusion strategies have limitations under different imaging conditions.

Compared with equal-weight evidence fusion, reliability weighting reduced ME by approximately $22.2\%$ on Self-collected-I and $13.9\%$ on Self-collected-II. The proposed method also achieved the lowest OuterME on all three cross-resolution datasets, improving registration accuracy at the image periphery. On RIVIR, its registration accuracy was slightly lower than that of descriptor concatenation and equal-weight fusion. Across all 170 test pairs, however, $\mathrm{SR}_{20}$ increased from $95.88\%$ for descriptor concatenation and $90.59\%$ for equal-weight fusion to $97.65\%$ for reliability-guided fusion. These results indicate that reliability-guided structural evidence fusion helps reduce registration failures and improves registration accuracy and stability across resolutions.

\begin{table*}[!tb]
	\centering
	\small
	\renewcommand{\arraystretch}{1.15}
	\caption{Ablation study of structural descriptors and fusion strategies. ME, MeanEPE, and OuterME are reported in VIS pixels, while PCK$_{20}$ and SR$_{20}$ are reported in percentages. The best and second-best results are highlighted in bold and underlined, respectively.}
	\label{tab:exp-front}
	\begin{tabular*}{\linewidth}
		{@{\extracolsep{\fill}}clccccc@{}}
		\toprule
		Dataset
		& Metric
		& \shortstack{Phase}
		& \shortstack{Contour}
		& Concatenation
		& \shortstack{Equal-weight}
		& SE-RFR \\
		\midrule

		\multirow{4}{*}{RIVIR}
		& ME $\downarrow$
		& 4.42 & 4.27 & \textbf{3.94}
		& \underline{4.06} & 4.28 \\

		& MeanEPE $\downarrow$
		& 16.25 & 5.97 & \textbf{5.86}
		& \underline{5.89} & 6.17 \\

		& PCK$_{20}$ $\uparrow$
		& 95.38 & 96.49 & \underline{96.75}
		& \textbf{96.84} & 96.57 \\

		& SR$_{20}$ $\uparrow$
		& \underline{98.00} & \textbf{100.00}
		& \textbf{100.00} & \textbf{100.00}
		& \textbf{100.00} \\
		\midrule[0.4pt]

		\multirow{4}{*}{UAV-TIRVis}
		& ME $\downarrow$
		& 8.76 & 8.75 & \underline{8.38}
		& \textbf{8.09} & 8.64 \\

		& OuterME $\downarrow$
		& 22.83 & 23.30 & 23.89
		& \underline{21.96} & \textbf{20.67} \\

		& PCK$_{20}$ $\uparrow$
		& 62.99 & 67.65 & \textbf{69.73}
		& \underline{68.84} & \textbf{69.73} \\

		& SR$_{20}$ $\uparrow$
		& 80.00 & \underline{84.00} & \textbf{92.00}
		& \underline{84.00} & \textbf{92.00} \\
		\midrule[0.4pt]

		\multirow{4}{*}{\shortstack{Self-\\collected-I}}
		& ME $\downarrow$
		& 13.01 & 9.79 & \underline{9.65}
		& 12.01 & \textbf{9.35} \\

		& OuterME $\downarrow$
		& 14.06 & 10.80 & \underline{9.68}
		& 11.50 & \textbf{8.79} \\

		& PCK$_{20}$ $\uparrow$
		& 58.33 & 78.33 & \underline{79.67}
		& 72.00 & \textbf{84.33} \\

		& SR$_{20}$ $\uparrow$
		& 70.00 & \underline{90.00} & \underline{90.00}
		& 80.00 & \textbf{100.00} \\
		\midrule[0.4pt]

		\multirow{4}{*}{\shortstack{Self-\\collected-II}}
		& ME $\downarrow$
		& 5.69 & \textbf{5.04} & \underline{5.20}
		& 5.86 & \textbf{5.04} \\

		& OuterME $\downarrow$
		& 6.14 & \underline{5.79} & \underline{5.79}
		& 6.12 & \textbf{5.70} \\

		& PCK$_{20}$ $\uparrow$
		& 90.53 & \textbf{96.40} & \underline{95.73}
		& 89.47 & \underline{95.73} \\

		& SR$_{20}$ $\uparrow$
		& 94.00 & \underline{98.00} & \underline{98.00}
		& 92.00 & \textbf{100.00} \\
		\midrule

		Overall
		& SR$_{20}$ $\uparrow$
		& 88.24 & 93.53 & \underline{95.88}
		& 90.59 & \textbf{97.65} \\
		\bottomrule
	\end{tabular*}
\end{table*}

\subsubsection{Back-End Ablation}

To assess the effects of coarse-to-fine residual field reconstruction and kernel selection, four configurations were compared. The first omitted the coarse residual field, the second used Gaussian kernels for both fields, the third used TPS kernels for both fields, and the fourth used the proposed TPS--Gaussian combination. Front-end structural evidence matching, local correspondence refinement, and residual field shrinkage were held fixed. When the coarse field was omitted, the search centers for additional structural points were determined directly from the initial similarity transformation. The results are reported in Table~\ref{tab:exp-kernels}.

Compared with the model without a coarse residual field, the proposed method reduced NME by 8.3\%, 4.2\%, and 1.6\% on UAV-TIRVis, Self-collected-I, and Self-collected-II, respectively. The corresponding reductions in OuterME were 12.2\%, 11.6\%, and 0.7\%. These results suggest that the coarse residual field provides useful spatial predictions for local correspondence searches at additional structural points, improving the estimation of
spatially varying deformation across resolutions. The performance of the kernel combinations varied across datasets. The configurations using only Gaussian or only TPS kernels performed better on some accuracy metrics, whereas the proposed TPS--Gaussian model achieved the highest overall registration success rate (97.65\%).

\begin{table}[!tb]
	\centering
	\caption{Ablation study of coarse-to-fine residual field reconstruction. G denotes the Gaussian radial basis function, and None indicates that the coarse field is omitted. NME and SR$_{20}$ are reported in percentages, while MeanEPE and OuterME are reported in VIS pixels. The best and second-best results are highlighted in bold and underlined, respectively.}
	\label{tab:exp-kernels}
	\renewcommand{\arraystretch}{1.15}
	\begin{tabular*}{\linewidth}
		{@{\extracolsep{\fill}}clcccc@{}}
		\toprule
		& Coarse field & None & G & TPS & TPS \\
		& Fine field   & G & G & TPS & G \\
		\midrule

		\multirow{2}{*}{RIVIR}
		& NME
		& \underline{0.328} & \textbf{0.319}
		& 0.329 & 0.335 \\
		& MeanEPE
		& 6.18 & 6.30
		& \textbf{5.85} & \underline{6.17} \\

		\midrule[0.4pt]
		\multirow{2}{*}{UAV-TIRVis}
		& NME
		& 0.188 & 0.182
		& \underline{0.179} & \textbf{0.173} \\
		& OuterME
		& 23.54 & 20.82
		& \textbf{20.47} & \underline{20.67} \\

		\midrule[0.4pt]
		\multirow{2}{*}{\shortstack{Self-\\collected-I}}
		& NME
		& 0.295 & \textbf{0.278}
		& 0.283 & \underline{0.283} \\
		& OuterME
		& 9.94 & 9.64
		& \underline{9.35} & \textbf{8.79} \\

		\midrule[0.4pt]
		\multirow{2}{*}{\shortstack{Self-\\collected-II}}
		& NME
		& 0.232 & 0.234
		& \underline{0.229} & \textbf{0.228} \\
		& OuterME
		& 5.74 & \underline{5.61}
		& \textbf{5.53} & 5.70 \\

		\midrule
		Overall & SR$_{20}$
		& \underline{96.47}
		& \underline{96.47}
		& \underline{96.47}
		& \textbf{97.65} \\
		\bottomrule
	\end{tabular*}
\end{table}

The effects of noise-aware shrinkage and geometric constraints were assessed with the global transformation and the reconstructed residual field held fixed. Four configurations were compared, namely, the full residual field without shrinkage, the SNR constraint alone, the geometric constraints alone, and the joint constraints. In addition to registration accuracy, the residual displacement violation rate (RD) was used to assess compliance with the geometric constraints. RD is the percentage of sampled locations at which the residual displacement magnitude exceeds the prescribed upper limit. The median shrinkage coefficient was also computed to characterize how compensation adapts to different imaging conditions. The results are reported in Table~\ref{tab:exp-shrinkage}.

On RIVIR, applying the SNR constraint reduced NME from 0.508\% for the full residual field to 0.335\%. This suggests that appropriate shrinkage of the nonlinear residual field can reduce the influence of local correspondence errors on the geometric transformation. With the SNR constraint alone, residual displacements still exceeded the limit at some locations on RIVIR and Self-collected-II. With geometric constraints, RD approached zero on both datasets. The joint constraints largely preserved the registration accuracy obtained with the SNR constraint alone. Both the relative Jacobian determinant violation rate and the local folding rate were zero for all configurations on the test data.

The median shrinkage coefficient of the proposed method was 0.362 on RIVIR and 0.971, 0.821, and 0.944 on the three cross-resolution datasets, respectively. These values indicate that the shrinkage mechanism adapts the magnitude of nonlinear residual compensation to the residual observations and geometric constraints. The joint constraints limited excessive residual displacements while maintaining the overall registration success rate.

\begin{table}[!tb]
	\centering
	\caption{Ablation study of noise-aware and geometrically constrained adaptive shrinkage. RD denotes the residual displacement violation rate, and Median $\eta$ denotes the median shrinkage coefficient. NME, RD, and SR$_{20}$ are reported in percentages, while MeanEPE is reported in VIS pixels. The best and second-best results are highlighted in bold and underlined, respectively.}
	\label{tab:exp-shrinkage}
	\renewcommand{\arraystretch}{1.15}
	\begin{tabular*}{\linewidth}
		{@{\extracolsep{\fill}}clcccc@{}}
		\toprule
		& SNR constraint
		& $\times$ & $\checkmark$ & $\times$ & $\checkmark$ \\
		& Geometry constraint
		& $\times$ & $\times$ & $\checkmark$ & $\checkmark$ \\
		\midrule

		\multirow{4}{*}{RIVIR}
		& NME
		& 0.508 & \textbf{0.335}
		& \underline{0.452} & \textbf{0.335} \\
		& MeanEPE
		& 9.07 & \underline{6.19}
		& 7.91 & \textbf{6.17} \\
		& RD
		& 2.3081 & 0.0757
		& \underline{$1.27{\times}10^{-5}$}
		& $\mathbf{2.55{\times}10^{-6}}$ \\
		& Median $\eta$
		& 1.000 & 0.362 & 0.843 & 0.362 \\

		\midrule[0.4pt]
		\multirow{3}{*}{UAV-TIRVis}
		& NME
		& \textbf{0.171} & \underline{0.173}
		& \textbf{0.171} & \underline{0.173} \\
		& RD
		& \textbf{0} & \textbf{0}
		& \textbf{0} & \textbf{0} \\
		& Median $\eta$
		& 1.000 & 0.971 & 1.000 & 0.971 \\

		\midrule[0.4pt]
		\multirow{3}{*}{\shortstack{Self-\\collected-I}}
		& NME
		& \underline{0.295} & \textbf{0.283}
		& \underline{0.295} & \textbf{0.283} \\
		& RD
		& \textbf{0} & \textbf{0}
		& \textbf{0} & \textbf{0} \\
		& Median $\eta$
		& 1.000 & 0.821 & 1.000 & 0.821 \\

		\midrule[0.4pt]
		\multirow{3}{*}{\shortstack{Self-\\collected-II}}
		& NME
		& 0.237 & \textbf{0.226}
		& 0.237 & \underline{0.228} \\
		& RD
		& 0.5334 & \underline{0.4031}
		& $\mathbf{1.23{\times}10^{-5}}$
		& $\mathbf{1.23{\times}10^{-5}}$ \\
		& Median $\eta$
		& 1.000 & 0.972 & 1.000 & 0.944 \\

		\midrule
		Overall & SR$_{20}$
		& \textbf{97.65} & \textbf{97.65}
		& \textbf{97.65} & \textbf{97.65} \\
		\bottomrule
	\end{tabular*}
\end{table}

\subsection{Discussion}
\label{sec:discussion}

SE-RFR achieved accurate and stable registration across resolutions and imaging conditions, with a more pronounced advantage in cross-resolution scenes. Relative to the comparison method with the lowest NME on each dataset, SE-RFR reduced NME by $58.5\%$, $22.1\%$, and $21.5\%$ on UAV-TIRVis, Self-collected-I, and Self-collected-II, respectively. The ablation results support the contributions of reliable structural matching and residual field reconstruction at native resolution to these gains. The former provides cross-modal structural correspondences for global geometric estimation. The latter compensates for local misalignment that remains after the global transformation. On RIVIR, the reference mapping has a global projective structure that can already be approximated well by a global mapping. The limited improvement on RIVIR suggests that the benefit of residual field reconstruction depends on the remaining geometric discrepancies and the reliability of local observations.

To further examine the influence of the geometric model, the similarity transformation used with POS-GIFT was replaced by a TPS model. The resulting NME values were $0.310\%$, $0.445\%$, $0.458\%$, and $0.310\%$ on RIVIR, UAV-TIRVis, Self-collected-I, and Self-collected-II, respectively. Although POS-GIFT with TPS achieved a lower NME on RIVIR, SE-RFR retained lower NME values on the other three datasets.

The median registration time per image pair ranged from 2.866 to 10.721~s across the four datasets. Initial structural correspondences are established at a common working scale and refined locally at native resolution. This approach limits the cost of front-end feature extraction while preserving the spatial localization information in the original images. Parameterizing the residual field with a finite set of control points avoids independent optimization of the displacement at each pixel. The computational cost depends primarily on the working scale, the local search range, and the number of valid geometric observations.

\begin{figure*}[!tb]
	\centering
	\includegraphics[width=\textwidth]{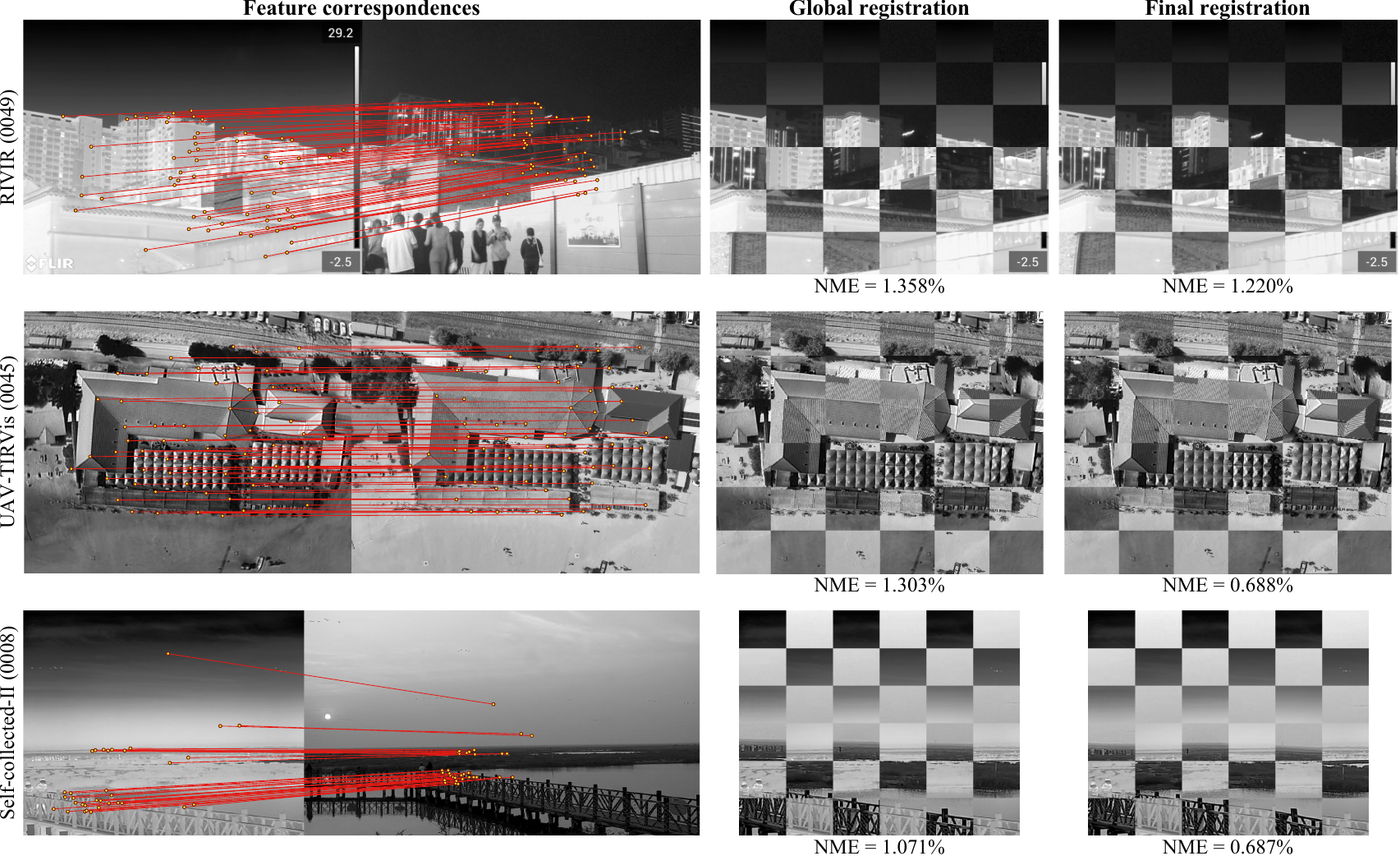}
	\caption{Registration results of SE-RFR in challenging scenes from three datasets. From left to right: feature correspondences, global registration results, and final registration results. The normalized median error (NME) is reported below each checkerboard image.}
	\label{fig:exp-limitations}
\end{figure*}

Fig.~\ref{fig:exp-limitations} illustrates the performance of SE-RFR in challenging scenes. In the RIVIR scene, residual compensation reduced NME from $1.358\%$ to $1.220\%$ despite marked differences in the appearance of structures across modalities. In the UAV-TIRVis scene with repetitive building structures, residual field reconstruction improved local contour alignment and reduced NME from $1.303\%$ to $0.688\%$. In the Self-collected-II scene, few structures were identifiable in both modalities. SE-RFR used structural correspondences along the horizon and on the foreground railing for spatial compensation, reducing NME from $1.071\%$ to $0.687\%$. These examples show that residual field reconstruction can improve global registration results even in the presence of substantial cross-modal appearance differences, repetitive structures, or sparse common structures.

Local refinement in SE-RFR depends on the initial geometric prediction and the spatial coverage of reliable observations. The benefit of residual compensation may be limited when the initial prediction error exceeds the local search range or too few common structures are available to establish valid local correspondences. A smooth, continuous residual field also has limited capacity to represent displacement discontinuities at occlusion boundaries or abrupt depth transitions. Improving the reconstruction of local deformation from limited geometric observations warrants further investigation.

\section{Conclusion}

A registration method based on structural evidence-guided residual field reconstruction (SE-RFR) was proposed to address modality differences, spatial sampling differences, and spatially varying geometric deformation in TIR and VIS images. Phase structure and contour geometry were fused through adaptive compatibility estimation and bidirectional reliability assessment to establish cross-modal structural correspondences. Dual-kernel residual field reconstruction enabled local correspondence refinement at native resolution and compensation for nonlinear geometric discrepancies. The compensation magnitude was adapted to estimated observation noise and geometric constraints to balance registration accuracy and geometric
plausibility. On two public and two self-collected datasets, SE-RFR achieved an overall registration success rate (SR$_{20}$) of $97.65\%$ and exhibited good accuracy and stability, particularly in cross-resolution scenes. The ablation results indicate that reliability-guided evidence fusion and dual-kernel residual field reconstruction improve registration stability, while adaptive shrinkage limits excessive residual displacements.

\begin{backmatter}
\bmsection{Disclosures}
The authors declare no conflicts of interest.
\bmsection{Data availability}
The public datasets used in this study are described in Refs.~\cite{liu2026urmif,vasile2025uav}. Upon acceptance of this article, the two self-collected datasets and their corresponding landmark annotations will be made publicly available on Zenodo, and the source code for SE-RFR will be released on GitHub.
\end{backmatter}
\bibliography{refs}
\end{document}